\documentclass[11pt]{article}

\usepackage{fullpage,times,url,natbib}

\usepackage{amsthm,amsfonts,amsmath,amssymb,epsfig,color,float,graphicx,verbatim}
\usepackage{algorithm,algorithmic}
\usepackage{mathtools,microtype}
\usepackage{tikz}
\usetikzlibrary{positioning,arrows.meta}

\usepackage{hyperref}
\hypersetup{
	colorlinks   = true, 
	urlcolor     = blue, 
	linkcolor    = blue, 
	citecolor   = black, 
	pdftitle={Adjacent Frobenius budgets in the sample complexity of spectrally constrained networks},
	pdfsubject={Worst-case Rademacher complexity under layerwise norm constraints}
}

\newtheorem{theorem}{Theorem}
\newtheorem{proposition}{Proposition}
\newtheorem{lemma}{Lemma}

\newtheorem{definition}{Definition}

\newtheorem{construction}{Construction}

\newcommand{\reals}{\mathbb{R}}
\newcommand{\E}{\mathbb{E}}

\newcommand{\be}{\mathbf{e}}
\newcommand{\bx}{\mathbf{x}}
\newcommand{\bw}{\mathbf{w}}

\newcommand{\bu}{\mathbf{u}}
\newcommand{\bv}{\mathbf{v}}
\newcommand{\bz}{\mathbf{z}}
\newcommand{\bc}{\mathbf{c}}

\newcommand{\bh}{\mathbf{h}}

\newcommand{\bq}{\mathbf{q}}
\newcommand{\bo}{\mathbf{o}}

\newcommand{\bxi}{\boldsymbol{\xi}}

\newcommand{\Fcal}{\mathcal{F}}

\renewcommand{\eqref}[1]{Eq.~(\ref{#1})}

\newcommand{\thmref}[1]{Thm.~\ref{#1}}

\newcommand{\R}{\mathbb R}
\newcommand{\Rad}{\mathcal R}
\newcommand{\op}{\mathrm{op}}

\title{A Sample Complexity Bound for Deep Neural Networks\\ with Frobenius and Operator Norm Constraints}
\author{Ohad Shamir\\University of Toronto and the Vector Institute}
\date{}
\begin{document}
\maketitle

\begin{abstract}
We prove a new size-independent Rademacher complexity bound (which implies sample complexity bounds) on the class of feedforward neural networks with Lipschitz activations, and weight matrices with bounded operator and Frobenius norms. For fixed operator norms, its dependence on the Frobenius norms scales as $\sum_{j}(b_jb_{j+1})^2$, where $b_j$ is a bound on the Frobenius norm of the matrix at layer $j$. Unlike existing bounds, it is simultaneously independent of the network width, has Frobenius-norm dependence that scales gracefully with the network depth, and applies to general Lipschitz coordinate-wise activations. 
\end{abstract}

\section{Introduction}\label{sec:model}

We consider the distribution-free sample complexity of learning vanilla feedforward neural networks, of the form 
\begin{equation}\label{eq:nn}
f(\bx)=\bw^\top \phi_{k-1}\left(W_{k-1}\phi_{k-2}\left(\ldots \phi_1(W_1\bx)\ldots\right)\right).
\end{equation}
Here, the input $\bx$ is a vector in the Euclidean unit ball (of arbitrary dimension), each $W_j$ is a weight matrix corresponding to layer $j$, $\bw$ is an output weight vector, $\phi_1,\ldots,\phi_{k-1}$ are fixed $1$-Lipschitz activation functions applied coordinatewise (where we assume $\phi_j(0)=0$, such as the ReLU), $k$ is the network depth, and its widths correspond to the dimensions of the weight matrices. For simpler predictor classes, such as linear predictors $\bx\mapsto\bw^\top\bx$, the sample complexity is well understood \cite{kst08,ssbd}. For neural networks, the picture is much less clear. 

Following many previous works \cite{bartlett98,nts,bft,nbs,grs}, we focus on \emph{size-independent} bounds, where the dimensions of the weight matrices are not constrained. Instead, learnability follows from bounding a norm of the weight matrices. This is motivated by large-scale learning systems, where the number of parameters can easily exceed the number of training examples. As in many of these works, we rigorously study the sample complexity through the \emph{Rademacher complexity} of the class: For a class $\Fcal$ of real-valued functions over the unit ball, this is
\[
 \Rad_n(\Fcal)=\sup_{\|\bx_i\|\le1}\E_{\bxi}\sup_{f\in\Fcal}\frac1n\sum_{i=1}^n\xi_if(\bx_i),
\]
where $\xi_1,\ldots,\xi_n$ are independent and uniform on $\{-1,+1\}$, and the outer supremum ranges over inputs $\bx_1,\ldots,\bx_n$ in the unit ball of some Euclidean space (whose dimension is unrestricted). We measure the sample complexity by the number of samples after which the Rademacher complexity is at most $\epsilon$,
\[
 N_{\Fcal}(\epsilon)=\min\{m:\Rad_n(\Fcal)\le\epsilon\text{ for all }n\ge m\},
\]
which we write as $N(\epsilon)$ when the class is clear. By standard results, this many samples suffice for uniform convergence of the empirical risk to the expected risk, up to $O(\epsilon)$, for any Lipschitz loss \cite{bm,mrt}. For example, for linear predictors, the class $\{\bx\mapsto\bw^\top\bx:\|\bw\|\le b\}$, where $\|\cdot\|$ is the Euclidean norm, satisfies $\Rad_n\le b/\sqrt n$ in any dimension, so $N(\epsilon)\le (b/\epsilon)^2$ \cite{mrt}. 

For neural networks, one might consider different matrix norms to bound the weight matrices. In this paper, we focus on the \emph{Frobenius norm} $\|\cdot\|_F$ (the Euclidean norm of the matrix entries), and consider networks with $\|W_j\|_F\le b_j$ and $\|\bw\|\le b$ for some fixed $b_1,\ldots,b_{k-1},b$. This is a natural choice, as it is simple and directly generalizes the Euclidean norm used for linear predictors. Moreover, it is closely connected to practice, since the most common form of explicit regularization when training neural networks, namely weight decay, exactly penalizes the Frobenius norms of the weight matrices.

\textbf{Frobenius norm bounds.} For this class of Frobenius-norm-constrained networks, a series of works \cite{nts,grs,sellke} bounded the sample complexity $N(\epsilon)$ by the \emph{product} of the Frobenius norms, i.e. $b\prod_{j<k} b_j$. Moreover, Golowich et al. \cite{grs} showed that this multiplicative dependence on the norms is essentially tight. However, such bounds are somewhat unsatisfying, since in realistic networks the Frobenius norms $b_j$ are typically larger than one, so $b\prod_{j<k}b_j$ grows exponentially with the depth $k$. Thus, these bounds cannot explain the learnability of deep networks used in practice. Unfortunately, this factor cannot be generally avoided without further assumptions, since it is necessary already for the class of width-1 networks of the form
\begin{equation}\label{eq:degenerate}
\bx\mapsto b\cdot b_2\cdots b_{k-1}\cdot\bu^\top\bx,\qquad \|\bu\|\le b_1 .
\end{equation}
Such a network computes a linear predictor $\bu^\top\bx$, followed by layers of width one that multiply by $b_2,\ldots,b_{k-1}$ and $b$. So this is just a class of linear predictors of Euclidean norm at most $b\prod_{j<k}b_j$, for which $N(\epsilon)$ is well-known to be of order $(b\prod_{j<k}b_j/\epsilon)^2$. However, this factor is really just a norm-scaling factor, which governs the Lipschitz constant of the network. 

To circumvent this issue, we follow previous works (such as \cite{bft,nbs,danielygranot-adl}), and \emph{disentangle} scaling and complexity. Specifically, besides using the Frobenius norm to bound the complexity of each matrix, we also bound their operator norms $\|\cdot\|_{\op}$ (i.e., largest singular value), to control scaling. Formally, fix norm budgets $0<l_j\le b_j$ for $1\le j<k$, and $b>0$. Let $\Fcal$ denote the class of all networks as in \eqref{eq:nn}, of any widths, with
\begin{equation}\label{eq:F}
 \|W_j\|_{\op}\le l_j,\qquad \|W_j\|_F\le b_j\quad(1\le j<k),\qquad \|\bw\|\le b ,
\end{equation}
and write $N(\epsilon)=N_{\Fcal}(\epsilon)$. The construction in \eqref{eq:degenerate} (with $b_j$ replaced by $l_j$) shows that $N(\epsilon)$ is still at least of order $(b\prod_{j<k}l_j/\epsilon)^2$ (see also \cite[Theorem~3.4]{bft}). However, this is generally much smaller than $(b\prod_{j<k}b_j/\epsilon)^2$, since the Frobenius norm of a matrix is at least its operator norm and can be much larger. Moreover, even networks with orthogonal weight matrices (so that $\prod_{j<k}l_j=1$) and $1$-Lipschitz activations are already highly expressive once they are deep enough (see for example the folding argument in \cite{anil2019sorting}). This leads to our main question:
\begin{center}
\emph{Assuming $b\prod_{j<k}l_j$ is controlled, how does the sample complexity scale with the Frobenius norms?}
\end{center}
Since the constraints $l_j,b_j$ can be re-parameterized as $l_j,b_j/l_j$, we can equivalently ask how $N(\epsilon)$ depends on the ratios $b_j/l_j$. When both constraints are tight, $(b_j/l_j)^2$ is the stable rank $\|W_j\|_F^2/\|W_j\|_{\op}^2$ of $W_j$, which can be large even when all operator norms equal one. 

To the best of our knowledge, existing bounds do not answer this question, at least in a fully satisfactory manner. Sellke \cite{sellke} refined the bound of \cite{grs} using operator norms, but it still scales with $\prod_{j<k}b_j^2$ in general. Bartlett, Foster and Telgarsky \cite{bft} bound the complexity by $b\prod_{j<k}l_j$ times a factor depending on the ratios $\|W_j^\top\|_{2,1}/l_j$, where $\|W_j^\top\|_{2,1}$ is the sum of the Euclidean norms of the rows of $W_j$. When the dimensions are unconstrained, this can be arbitrarily larger than the Frobenius norm: in general only $\|W_j^\top\|_{2,1}\le\sqrt d\,\|W_j\|_F$, where $d$ is the largest width. Neyshabur, Bhojanapalli and Srebro \cite{nbs} provide a bound using the stable ranks, but it also includes a polynomial dependence on the network width, whereas we are interested in size-independent bounds. Other bounds that are not size-independent include \cite{prp,ledent,longsedghi}. Perhaps closest to our work is the approximate description length approach of Daniely and Granot \cite{danielygranot-adl}, who also consider operator and Frobenius norm constraints, and their innovative proof technique is closely related to ours. For networks with smooth activations, of width at most $d$, fixed depth, and weight matrices with fixed operator norms and Frobenius norms at most $R$, they show that
\begin{equation}\label{eq:adl}
N(\epsilon)~\leq~\widetilde O_k\Big(\frac{dR^2}{\epsilon^2}\Big)~,    
\end{equation}
where the $\widetilde{O}_k(\cdot)$ notation hides dependencies on the depth $k$, as well as the operator norms and the structure of the activations. However, the bound is not size-independent, due to the explicit dependence on $d$. Moreover, the hidden dependencies in $\widetilde{O}_k(\cdot)$ include a $\log^k(d)$ factor, which grows exponentially with the depth, and other unspecified constants depending on the depth. Finally, the bound requires highly smooth activations, which excludes for example the commonly-used ReLU.  See Subsection~\ref{subsec:adl} for more details and a comparison to our result and techniques. 

\textbf{Our contribution.} We prove that when all operator norms are fixed, the sample complexity is upper bounded by a sum over \emph{pairwise products} of Frobenius norms across layers. Specifically, our main result is the following:

\begin{theorem}\label{thm:main}
For any $k\geq 3$, fixed choice of $1$-Lipschitz activations and $\epsilon\le b\prod_{j<k}l_j$, the class defined in \eqref{eq:F} satisfies
\[
 N(\epsilon)\ \le\ c\left(\frac{b\prod_{j<k}l_j}{\epsilon}\right)^4 \cdot
       \sum_{j=1}^{k-2}\left(\frac{b_jb_{j+1}}{l_jl_{j+1}}\right)^2\cdot 
       \log^3\!\left(\frac{2k\,b\prod_{j<k}l_j}{\epsilon}\max_{j<k}\frac{b_j}{l_j}\right)
\]
where $c>0$ is a universal constant.
\end{theorem}

Compared to the existing bounds discussed earlier,  Theorem~\ref{thm:main} has no dependence on the width, holds for every fixed $1$-Lipschitz activation vanishing at zero, and scales gracefully with the network depth $k$. We also note that in the setting of \cite{danielygranot-adl}, our bound reduces to $\widetilde O(kR^4/\epsilon^4)$. Since $\|W\|_F^2\leq O(d)$ for matrices of dimension $d$ and bounded operator norm (as they assume), the bound is always at most $O(k d R^2/\epsilon^4)$\footnote{Their setting also differs from ours in that the inputs are allowed to come from the larger domain $[-1,+1]^d$,  rather than the unit Euclidean ball. However, their proof technique appears to lead to a linear $d$ dependence even if we constrain their inputs to the unit Euclidean ball, see Subsection \ref{subsec:adl}}. Comparing this bound to \eqref{eq:adl}, we see that the dependence of our bound on the norms is never worse than theirs, and is much better when $R^2\ll d$. On the flip side, the dependence on $\epsilon$ in our bound is quartic ($1/\epsilon^4$) rather than quadratic (although a similar dependence on $\epsilon$ also appears in \cite{grs}). Moreover, the proof is not readily extendable to having a fixed non-zero reference matrix (namely, replacing a norm constraint on $W_j$ by a norm constraint on $W_j-W_j^0$ for some fixed matrix $W_j^0$, as was done for example in \cite{bft,danielygranot-adl}). 

The proof is based on randomly compressing the network, layer by layer, into one of a finite family of networks whose widths depend only on the norms. We sketch the approach and compare to existing techniques in Section~\ref{sec:sketch}, followed by a full proof in Section \ref{sec:proof}. 

\textbf{AI usage statement.} The proof of the theorem was discovered by GPT-6.2 Astra. After initial unsuccessful attempts, the author suggested focusing on depth-$3$ networks (the shallowest networks in which the ``right'' norm dependence is unclear), after which the basic idea emerged and was later extended to higher depths. The author then worked together with ChatGPT and Claude to heavily simplify and clarify the initial argument. The author wrote and checked the final version of the paper, and takes full responsibility for it.

\section{Proof sketch and comparison to previous work}\label{sec:sketch}

In this section, we sketch the proof of \thmref{thm:main}, followed by a comparison to previous work, in particular \cite{danielygranot-adl}.

\subsection{Proof sketch of \thmref{thm:main}}\label{subsec:sketch}

By rescaling, we may assume without loss of generality that $l_j=b=1$, so every layer is a contraction and hidden layer $j$ has Frobenius budget $b_j\ge1$. By a standard reduction from Rademacher complexity to covering numbers (the Dudley entropy integral), it is enough to show that for every fixed set of samples $\bx_1,\ldots,\bx_n$, the set of output vectors $\{(f(\bx_1),\ldots,f(\bx_n)):f\in\Fcal\}$ has a cover of radius $t$ in (a normalized) Euclidean norm, of finite size $\mathcal N(t)$ satisfying
\begin{equation}\label{eq:covnum}
 \log\mathcal N(t)\lesssim t^{-4}\textstyle\sum_jb_j^2b_{j+1}^2
\end{equation}
up to logarithms. Through the Dudley integral, the power $t^{-4}$ translates to the $\epsilon^{-4}$ dependence in Theorem~\ref{thm:main}.

The cover we use consists of the outputs of small depth-$k$ \emph{compressed networks}, where the weight matrix in each layer $j$ has dimension $m_j\times m_{j-1}$ where $m_j\approx b_{j+1}^2/t^2$. Thus, the number of parameters of each matrix is $m_{j-1}m_j\approx b_j^2b_{j+1}^2/t^4$, and summing over the layers leads to a bound as in \eqref{eq:covnum}. To show that every network is close to some compressed network, we randomly compress it to an element of the cover, and prove that the expected squared distance is at most $t^2$. Thus, by the probabilistic method, an element of the cover at distance at most $t$ must exist. 

The randomized construction of the compressed networks proceeds iteratively over the layers. We first describe how we compress a single layer, and then how these compressions are accumulated. 

\textbf{Compressing the first layer.} 
For the first layer, the input is projected onto the top $m_0\approx b_1^2/t^2$ principal directions of the (fixed) sample $\bx_1,\ldots,\bx_n$, using a matrix $\Pi$ that depends on the sample but not on the network. This induces a matrix $U_1=W_1\Pi$ and a vector $\bc_0=\Pi^\top\bx$ (for some fixed input $\bx$), used later in the construction. We note that our choice of $m_0$ (for small $t$) ensures that $U_1 \bc_0 = W_1\Pi \Pi^\top \bx\approx W_1\bx$ on average over the samples.

\textbf{Compressing the following layers.}
Suppose (by induction) that we have already compressed layers $1,\ldots,j-1$, and now wish to compress layer $j$. The compression itself depends only on the weight matrices (and, through the first layer, on the fixed sample $\bx_1,\ldots,\bx_n$), and on the random choices made so far. However, to describe what the compressed network computes, it is convenient to consider some arbitrary fixed input $\bx$, which, together with the construction so far, induces the compressed vectors $\bc_0,\ldots,\bc_{j-1}$.

Accordingly, fix such an input $\bx$, as well as the random choices made so far. Denote by $\bh_{j-1}\in\R^{d_{j-1}}$ the output of layer $j-1$ of the original network, so that layer $j$ computes $\bh_j=\phi_j(W_j\bh_{j-1})\in\R^{d_j}$. The compressed network has so far computed a short vector $\bc_{j-1}\in\R^{m_{j-1}}$. The construction for the previous layer provides a matrix $U_j\in\R^{d_j\times m_{j-1}}$ such that $U_j\bc_{j-1} \approx W_j\bh_{j-1}$. Applying $\phi_j$ coordinatewise (up to some rounding and clipping needed for the cover to be finite), gives an approximation  $\bar\bh_j\in\R^{d_j}$ of $\bh_j$, which is the output of layer $j$ in the original network.

The compressed network never computes $\bar\bh_j$ in full. Instead, we draw $m_j$ indices $a_1,\ldots,a_{m_j}$ independently from $\{1,\ldots,d_j\}$, according to a probability vector $\mathbf p$ that depends on $U_j$, $W_j$ and $W_{j+1}$. With $s_a=(m_jp_a)^{-1/2}$, we set row $\tau$ of the compressed weight matrix $R_j\in\R^{m_j\times m_{j-1}}$ to the rescaled row $s_{a_\tau}(U_j)_{a_\tau,:}$, rounded to a fine grid. Similarly, the compressed activation $g^{(j)}_\tau$ is chosen from a fixed finite set of univariate functions, that can approximate the rescaled activation $u\mapsto s_{a_\tau}\phi_j(u/s_{a_\tau})$ for any possible value of $s_{a_\tau}$. The compressed layer $j$ then computes
\[
 (\bc_j)_\tau=g^{(j)}_\tau\big(\operatorname{clip}((R_j\bc_{j-1})_\tau)\big)=s_{a_\tau}\,\bar h_{j,a_\tau},\qquad \tau=1,\ldots,m_j .
\]
In words, it computes only the sampled coordinates of $\bar\bh_j$, rescaled. Finally, Lemma~\ref{lem:sampler} provides a matrix $U_{j+1}$ such that $U_{j+1}\bc_j\approx W_{j+1}\bar\bh_j$, and thus an approximation of the next preactivation $W_{j+1}\bh_j$. This completes the step from layer $j$ to layer $j+1$. The compressed layer is described by the rounded matrix $R_j$ and the activations $g^{(j)}_1,\ldots,g^{(j)}_{m_j}$. The full-width matrices $U_j,U_{j+1}$ are not part of this description, nor are the indices $a_\tau$, so the description does not depend on the original width $d_j$.

\textbf{Accumulating errors.} Having described the construction for each layer, we need to account for how the estimation errors accumulate over the $k$ layers. If the estimate $U_{j+1}\bc_j$ of each layer added zero-mean noise with some fixed variance $\delta$, the final squared error would be of order $k\delta$. We would then need $\delta\approx t^2/k$, and the widths $m_j$, and hence the cover, would grow with the depth. Instead, we choose $\mathbf p$ and $U_{j+1}$ so that
\[
 \E\big\|U_{j+1}\bc_j-W_{j+1}\bar\bh_j\big\|^2\ \le\ \underbrace{\delta\Big(\|\bar\bh_j\|^2-\|W_{j+1}\bar\bh_j\|^2\Big)}_{\text{(i)}}+\underbrace{\frac{\delta\,\|\bar\bh_j\|^2}{k}}_{\text{(ii)}} .
\]
Let us explain where each of the two terms in the upper bound comes from.
\begin{itemize}
    \item Term (i) is proportional to the part of the squared norm of $\bar\bh_j$ that $W_{j+1}$ ``destroys''. To get it, we write $\bar\bh_j=\bh^{\parallel}+\bh^{\perp}$, where $\bh^{\parallel}$ is the component along the top right singular vectors of $W_{j+1}$ (those with singular values above $1/2$, of which there are fewer than $4b_{j+1}^2$), and $\bh^{\perp}$ is the rest. Part of the sampled coordinates give an estimate $\widehat\bh^{\parallel}$ of $\bh^{\parallel}$, by sketched least squares with leverage-score sampling \cite{dmms}. 
    The remaining sampled coordinates estimate $W_{j+1}(\bar\bh_j-\widehat\bh^{\parallel})$, by importance sampling with probabilities proportional to the squared column norms of $W_{j+1}$, as in approximate matrix multiplication \cite{dkm}. The overall estimate of $W_{j+1}\bar\bh_j$ is $W_{j+1}\widehat\bh^{\parallel}$ plus this second estimate. Since the second estimate targets $W_{j+1}(\bar\bh_j-\widehat\bh^{\parallel})$, which includes the error of $\widehat\bh^{\parallel}$, the overall error equals the error of the second estimate. The variance of the second estimate is proportional to
\[
 \|\bar\bh_j-\widehat\bh^{\parallel}\|^2=\|\bh^{\perp}\|^2+\|\bh^{\parallel}-\widehat\bh^{\parallel}\|^2\ \lesssim\ \|\bh^{\perp}\|^2 ,
\]
where the inequality holds whenever the sketched least-squares step succeeds (see term (ii) for when it fails). Finally, since $\bar{\bh}_j=\bh^{\parallel}+\bh^{\perp}$, where $\bh^{\parallel}$ and $\bh^{\perp}$ lie in orthogonal singular subspaces of $W_{j+1}$, $\|W_{j+1}\bh^{\parallel}\|\le\|\bh^{\parallel}\|$, and $\|W_{j+1}\bh^{\perp}\|\le\|\bh^{\perp}\|/2$, we have
\begin{align*}
 \|\bar\bh_j\|^2-\|W_{j+1}\bar\bh_j\|^2
  &=\|\bh^{\parallel}\|^2+\|\bh^{\perp}\|^2-\|W_{j+1}\bh^{\parallel}\|^2-\|W_{j+1}\bh^{\perp}\|^2\\
 &\ge\ \|\bh^{\perp}\|^2-\|W_{j+1}\bh^{\perp}\|^2\ \ge\ \tfrac34\|\bh^{\perp}\|^2 .
\end{align*}
Combining the last two displayed equations, the estimator variance is at most a constant times the squared norm lost, $\|\bar\bh_j\|^2-\|W_{j+1}\bar\bh_j\|^2$.

    \item Term (ii) comes from the sketched least-squares step, which succeeds only if the sampled coordinates sketch the top singular directions well. By a matrix Chernoff bound \cite{tropp}, using about $b_{j+1}^2\log(kb_{j+1})$ of the samples for this step, it fails with probability at most $1/k$. A failure costs at most $\delta\|\bar\bh_j\|^2$, so summed over the $k$ layers these terms contribute only $O(\delta)$. Requiring failure probability $1/k$ costs a number of samples only logarithmic in $k$.
\end{itemize}

To see why this kind of estimator helps to avoid depth dependencies, consider the exact layer outputs $\bh_j$. Every layer is a contraction, and the activations do not increase norms ($|\phi_j(s)|\le|s|$), so $\|\bh_{j+1}\|\le\|W_{j+1}\bh_j\|$. Hence, summed over the layers, the norm losses telescope:
\[
 \sum_j\big(\|\bh_j\|^2-\|W_{j+1}\bh_j\|^2\big)\ \le\ \sum_j\big(\|\bh_j\|^2-\|\bh_{j+1}\|^2\big)\ \le\ \|\bh_0\|^2=\|\bx\|^2\le1 .
\]
So, as long as the estimates $\bar\bh_j$ stay close to $\bh_j$, the total variance over all layers is $O(\delta)$, whatever the depth. The proof makes this precise by tracking, from layer to layer, the squared error plus a small multiple $\lambda\approx\delta$ of the squared norm of the estimate. The variance added at each layer is paid for by the decrease of the second term at that layer. The same accounting pays for replacing each activation by one from a finite set, whose error is proportional to $|y|-|\phi(y)|$, the norm lost by the activation.

\subsection{Comparison of techniques to previous work}\label{subsec:adl}

Our proof follows the general approach of approximating each network in the class by an element of a finite set, constructed layer by layer in a randomized manner, as in \cite{bft,danielygranot-adl}. However, the details differ.

Bartlett, Foster and Telgarsky \cite{bft} build covers layer by layer, using Maurey’s sparsification lemma for each layer as in \cite{zhang}. In effect, they sparsify each weight matrix while keeping the hidden layers at full width. This gives a $1/\epsilon^2$ rate (unlike our $1/\epsilon^4$), but requires bounding $(2, 1)$-type norms rather than the Frobenius norm. In contrast, we compress the hidden layers
themselves, by sampling coordinates of each layer and estimating the action of the next matrix, as in approximate matrix multiplication \cite{dkm}. Thus each matrix is compressed in both rows and columns. This allows a size-free cover with Frobenius constraints, at the price of the $1/\epsilon^4$ rate. Compression-based covers are also
used in \cite{agnz,suzuki}. 

We now turn to compare our approach to that of Daniely and Granot \cite{danielygranot-adl}, which is conceptually closest to ours. In their paper, they propose to measure the complexity of a class by its \emph{approximate description length}: roughly, the number of bits needed to describe each function in the class by a random description, from which one can compute, at each input, an unbiased estimate of the function's output with controlled variance. For neural networks, they construct such descriptions layer by layer, by randomly sketching each layer and composing the resulting estimates. Like ours, their approach therefore replaces each network by a random, compressed version whose description is much shorter than the original number of parameters, and estimates the action of each weight matrix by random sampling. However, the two compressions differ in two important ways: 
\begin{itemize}
    \item First, the input to the next activation is estimated differently. Daniely and Granot compress the vector of outputs of the current hidden layer and the weight matrix of the next layer independently, and multiply the two estimates. Their analysis bounds the variance of each coordinate of the estimated hidden vector. Summing these bounds to control its expected squared Euclidean error introduces a factor equal to the hidden width, even when the true vector has norm at most one \cite[Lemma~4.10]{danielygranot-adl}. In contrast, we use the next weight matrix to choose which coordinates of the current layer to sample, and estimate the matrix-vector product directly. The resulting expected squared error is independent of the width, and its leading term is proportional to the decrease in squared norm when the matrix is applied. Summing these decreases controls how the error accumulates over the layers. 
    \item Second, what the compression must preserve differs. Daniely and Granot use smoothness to ensure that the compressed network is correct in expectation at each input, through each activation \cite[Lemma~4.16]{danielygranot-adl}. Our cover only requires the compressed network to have small mean squared error on the sample. So we can allow bias after an activation, and control the error using Lipschitzness alone. This is what allows nonsmooth activations such as the ReLU.
\end{itemize}

\section{Proof of \thmref{thm:main}}\label{sec:proof}

Throughout the proof, we write the network as in \eqref{eq:nn} layer-by-layer:
\[
 \bh_0(\bx)=\bx,\qquad \bz_j(\bx)=W_j\bh_{j-1}(\bx),\qquad \bh_j(\bx)=\phi_j(\bz_j(\bx))\quad(1\le j<k),
 \qquad f(\bx)=\bw^\top \bh_{k-1}(\bx).
\]
We call $\bz_j(\bx)$ and $\bh_j(\bx)$ the preactivation and activation of layer $j$, and for convenience write $W_k=\bw^\top$.

\subsection{Step 1: Reduction to the $l_j=1$, $b=1$ case}\label{sec:general-budgets}
We first observe that it is sufficient to consider the case where $l_j=1$ for all $j$ (and hence $b_j\geq 1$), and $b=1$, namely proving a bound of the form
\[
\frac{1}{\epsilon^4}\cdot \sum_{j=1}^{k-2}(b_j b_{j+1})^2\cdot \log^3\!\left(\frac{2k}{\epsilon}\max_{j<k}b_j\right)~~,~~ \epsilon\in (0,1]~.
\]
To see this, observe that for any given network in our class, if we substitute
\[
W_j\mapsto\frac{W_j}{l_j},\qquad \phi_j\mapsto\Big(u\mapsto\frac{\phi_j(l_1\cdots l_j\,u)}{l_1\cdots l_j}\Big),\qquad \bw\mapsto \frac{1}{b}\bw,
\]
then the resulting network computes the same function as the original network, divided by a $b\prod_{j<k} l_j$ factor (this can be formally shown by induction). Since the Rademacher complexity is linear in rescaling of the network outputs, we get that the original Rademacher complexity is exactly $b\prod_{j<k}l_j$ times that of the normalized class. Plugging into the bound yields Theorem \ref{thm:main}. 

\subsection{Step 2: Constructing a finite cover}\label{sec:cover-def}

Fix the sample $X=(\bx_1,\ldots,\bx_n)$ and define the norm 
$$\|f\|_X:=\sqrt{\frac{1}{n}\sum_{i=1}^{n}f(\bx_i)^2}~.$$

The set of networks $f$ in our class induce a set of vectors on $\reals^n$, along with a metric induced by $\|.\|_X$. Our goal will be to construct a small finite cover $\mathcal C$ of this set: Specifically, we say that $\mathcal C$ is a \emph{radius-$t$ cover}, if every network $f$ in our class has some $c\in\mathcal C$ with $\|f-c\|_X\le t$. We upper bound the size of such a cover, denoted as $\mathcal N(t)$, and then use a standard tool (the Dudley entropy integral) to convert this to an upper bound on the Rademacher complexity w.r.t. $X$. Since the bound will apply uniformly for any $X$, the theorem will follow. In this subsection, we describe how the cover is constructed, and in the next subsection, we show that each network $f$ in our class is indeed close to an element in the cover. 

The cover will consist of the vector of outputs (given $X$), of small  \emph{compressed networks} taken from an explicit finite family. Formally, given a cover radius $0<t\le1$, let $\delta=t^2/c_*$ for some large universal constant $c_*$, and denote $\alpha=\delta/k$. A compressed network has widths $m_0,m_1,\ldots,m_{k-1}$,
which will depend only on the norm budgets, $k$ and $t$. It maps input $\bx$ to
\[
 \bc_0(\bx)=\Pi^\top \bx\in\R^{m_0},\qquad
 \bc_j(\bx)_\tau=g^{(j)}_\tau\big(\operatorname{clip}_{\theta_j}((R_j\bc_{j-1}(\bx))_\tau)\big)\quad(1\le\tau\le m_j,\ 1\le j\le k-1),
\]
and outputs $c(\bx)=\widetilde \bw^\top \bc_{k-1}(\bx)$. We call $\bc_j(\bx)\in\R^{m_j}$ the \emph{compressed layer} $j$. Here $\operatorname{clip}_\theta(u)=\max(-\theta,\min(\theta,u))$. Its ingredients, and the finitely many values each may take, are as follows. 
\begin{itemize}
\item \emph{Widths} (fixed). Put $m_0=\lceil b_1^2/\delta\rceil$ and, for $1\le j\le k-1$,
\[
 m_j=\big\lceil c_2b_{j+1}^2\log(2kb_{j+1})\big\rceil+\Big\lceil\frac{16b_{j+1}^2}{\delta}\Big\rceil\le \frac{cb_{j+1}^2\log(2kb_{j+1})}{\delta},
\]
with $c_2$ from Lemma~\ref{lem:sampler}. By that lemma, this is the number of samples needed to compress a weight matrix with Frobenius norm $b_{j+1}$.
\item \emph{Input projection} (fixed). The columns of $\Pi$ are the top $m_0$  eigenvectors of $\Sigma=n^{-1}\sum_i\bx_i\bx_i^\top$, padded with zero columns if needed.
\item \emph{Weights} (chosen from nets). Each row of $R_j\in\R^{m_j\times m_{j-1}}$ lies in a fixed $(\alpha/\sqrt{m_j})$-net $\mathcal R_j$ (namely, a cover of radius $(\alpha/\sqrt{m_j})$ w.r.t. the \emph{Euclidean} norm) of the ball of radius $2\varrho_j/\sqrt{m_j}$ in $\R^{m_{j-1}}$, and $\widetilde \bw$ lies in a fixed $\alpha$-net $\mathcal R_k$ of the ball of radius $\varrho_k$ in $\R^{m_{k-1}}$. Here $\varrho_1=b_1$ and $\varrho_j=c_1m_{j-1}(1+b_j)^2$ for $2\le j\le k$, with $c_1$ from Lemma~\ref{lem:sampler}. By standard bounds on size of Euclidean nets~\cite[Corollary~4.2.13]{vershynin2018hdp}, we can
choose these nets so that
\[
 |\mathcal R_j|
 \le \left(1+\frac{4\varrho_j}{\alpha}\right)^{m_{j-1}}
 \quad (1\le j<k),
 \qquad
 |\mathcal R_k|
 \le \left(1+\frac{2\varrho_k}{\alpha}\right)^{m_{k-1}}.
\]
\item \emph{Clipping levels} (fixed). $\theta_j=2b_j/\sqrt{m_j}$. Clipping keeps every activation input in $[-\theta_j,\theta_j]$, so a finite set of activations accurate on that interval suffices. It never increases the error, because the rescaled true preactivation at the corresponding coordinate of the original layer can be shown to lie in the same interval anyway (see the proof of Lemma~\ref{lem:one-layer}).
\item \emph{Activations} (chosen from a cover). Each $g^{(j)}_\tau$ is chosen from a certain cover  $\mathcal G_j$ of coordinate-wise Lipschitz activations, specified in Lemma~\ref{lem:scalar-activation} in the appendix (with parameters $\theta=\theta_j$ and $\beta=\alpha/\sqrt{m_j}$). 
\end{itemize}

We note that each weight matrix at layer $j$ has $m_{j-1}m_j\asymp b_j^2b_{j+1}^2/t^4$ entries. This is ultimately where the dependence on the sum of $b_j^2 b_{j+1}^2$ in the theorem comes from. 

\begin{definition}[Descriptions]\label{def:description}
A \emph{description} $\mathbf d$ consists of the choices above: matrices $R_j$ with rows in $\mathcal R_j$, activations $g^{(j)}_1,\ldots,g^{(j)}_{m_j}\in\mathcal G_j$ ($1\le j<k$), and a row $\widetilde \bw\in\mathcal R_k$. Let $c_{\mathbf d}$ be the output of the corresponding compressed network, $\mathcal D$ the set of descriptions, and $\mathcal C(t)=\{(c_{\mathbf d}(\bx_i))_{i\le n}:\mathbf d\in\mathcal D\}$.
\end{definition}

\begin{lemma}[Size of set of descriptions]\label{lem:count}
$\log|\mathcal D|\le ct^{-4}\log^3(2k\max_{j<k}b_j/t)\sum_{j=1}^{k-1}b_j^2b_{j+1}^2$.
\end{lemma}

\begin{proof}
For each hidden layer $j<k$ and each of its $m_j$ coordinates, the
description specifies one row of $R_j$ from $\mathcal R_j$ and one
activation function from $\mathcal G_j$. It also specifies the output layer vector
by choosing an element from $\mathcal R_k$. Therefore,
\begin{equation}\label{eq:logD}
     \log|\mathcal D|
 \le \log|\mathcal R_k|
     + \sum_{j=1}^{k-1} m_j
       \bigl(\log|\mathcal R_j|+\log|\mathcal G_j|\bigr).
\end{equation}

Write $q=\log(2k\max_{j<k}b_j/t)$.
Recall that $b_k=1$ in the normalized setting. By the choice of widths,
\[
 m_0\le \frac{c b_1^2}{\delta},
 \qquad
 m_j\le \frac{c b_{j+1}^2 q}{\delta} \quad (1\le j<k).
\]
Since $\alpha=\delta/k$ and
$\varrho_j=c_1m_{j-1}(1+b_j)^2$ for $j\ge2$, the ratios
$\varrho_j/\alpha$ are bounded by a fixed polynomial in
$k$, $\max_{j<k}b_j$, and $1/t$. The same holds for $j=1$, where
$\varrho_1=b_1$. Thus the bounds on $|\mathcal R_j|$ above give
\[
 \log|\mathcal R_j|\le c m_{j-1}q \quad (1\le j<k),
 \qquad
 \log|\mathcal R_k|\le c m_{k-1}q.
\]
In particular, the rows of $R_j$ contribute at most
\[
 m_j\log|\mathcal R_j|
 \le c m_{j-1}m_jq
 \le c\delta^{-2}q^3 b_j^2b_{j+1}^2
\]
at layer $j$, including $j=1$ by the bound on $m_0$. For the activation choices, Lemma~\ref{lem:scalar-activation} in the appendix, 
with $\theta=\theta_j$ and $\beta=\alpha/\sqrt{m_j}$, leads to
\[
 \log|\mathcal G_j|
 \le c\delta^{-1}\log^2\!\left(2+\frac{2b_j}{\alpha}\right)
 \le c\delta^{-1}q^2.
\]
Plugging the bounds into \eqref{eq:logD} above, we get
\[
 \log|\mathcal D|
 \le c\delta^{-1}q^2
   + c\delta^{-2}q^3
     \sum_{j=1}^{k-1}(b_j^2+1)b_{j+1}^2
 \le c\delta^{-2}q^3\sum_{j=1}^{k-1}b_j^2b_{j+1}^2.
\]
The last inequality uses $b_j\ge1$, $q\ge1$, and $\delta\le1$.
Substituting $\delta=t^2/c_*$ gives
the claimed bound.
\end{proof}

\subsection{Step 3: Random compression of a network}\label{sec:encoder}

The cover $\mathcal C(t)$ is a fixed set. To show that every network $f$ in the class is within $t$ of some element of it, we use a random procedure that takes $f$ and outputs a description $\mathbf d(f)\in\mathcal D$, i.e., a candidate cover element. In the next subsection, we will show that $\E\|c_{\mathbf d(f)}-f\|_X^2\le t^2$. So by the probabilistic method, we get that \emph{some} element $c_f\in \mathcal C(t)$ must satisfy $\|c_f-f\|_X\leq t$. Since this holds for any $f$, it follows that $\mathcal C(t)$ is indeed a radius-$t$ cover. 

In order to show this, we first focus on a single weight matrix $W$, with $d$ columns, and on a vector $\bv\in\R^d$ it is applied to (in the construction, $W=W_{j+1}$ and $\bv=\bar\bh_j$, the full-width estimate of layer $j$ from Section~\ref{subsec:sketch}). The key observation is that $W\bv$ can be estimated without bias from only a few randomly sampled coordinates of $\bv$, with an error that does not depend on $d$, and whose main term is proportional to the squared norm lost when applying $W$. Formally, we have the following key lemma:
\begin{lemma}[Estimating a matrix-vector product from few coordinates]\label{lem:sampler}
Let $0<\delta<1/4$, $\|W\|_{\op}\le1$, $\|W\|_F\le b$ with $b\ge1$. Let $r$ be the number of singular values of $W$ above $1/2$ (note that $r<4b^2$, since the sum of the values squared is at most $b^2$). Let $Q\in\R^{d\times r}$ have as orthonormal columns the corresponding right singular vectors. Let $\mathbf{p}$ be a distribution on the $d$ input coordinates with
\begin{equation}\label{eq:sampler-weights}
 \|Q_{a,:}\|^2\le4rp_a,\qquad \|W_{:,a}\|^2\le4b^2p_a .
\end{equation}
Draw $a_1,\ldots,a_m$ independently from $\mathbf{p}$, with $m=\lceil c_2b^2\log(2kb)\rceil+\lceil16b^2/\delta\rceil$ for a universal constant $c_2$, and for $\bv\in\R^d$ let $\bo(\bv)\in\R^m$ be the vector of rescaled observations $\bo(\bv)_\tau=v_{a_\tau}/\sqrt{mp_{a_\tau}}$. There is a matrix $U$ with $m$ columns, determined by $W,\mathbf{p}$ and the draws, with $\|U\|_F\le c_1m(1+b)^2$, such that for every fixed $\bv$,
\begin{equation}\label{eq:relative-sampler}
 \E\,U\bo(\bv)=W\bv,\qquad
 \E\|U\bo(\bv)-W\bv\|^2\le\delta\Big(\|\bv\|^2-\|W\bv\|^2+\frac{\|\bv\|^2}{k}\Big).
\end{equation}
If $v_a=0$ whenever $p_a=0$, then $\E\|\bo(\bv)\|^2=\|\bv\|^2$.
\end{lemma}

The proof (in Appendix~\ref{app:sampler-proof}) works by writing $\bv=QQ^\top\bv+\bv_\perp$, where $\bv_\perp$ is the component of $\bv$ outside the column space of $Q$, and estimating each summand separately. Specifically, part of the draws are used to estimate $Q^\top\bv$ by sketched least squares with leverage-score sampling \cite{dmms}. The remaining draws estimate the rest, $W(\bv-Q\widehat\bq)$ where $\widehat\bq$ is the first estimate, by importance sampling as in approximate matrix multiplication \cite{dkm}. The $1/k$ term in the upper bound comes from $m$'s logarithmic dependence on $k$ in the  lemma statement.

Having defined this randomized estimate, we now describe how an entire network is  compressed layer-by-layer, where each weight matrix $W_j$ has $d_j$ rows (so $W_{j+1}$ has $d_j$ columns):

\begin{construction}[Random network compression]\label{con:encoder}
Given a network $f$, set $U_1=W_1\Pi$. For each $j=1,\ldots,k-1$,
given $U_j\in\R^{d_j\times m_{j-1}}$, proceed as follows.
\begin{enumerate}
\item[(a)] Define a distribution $\mathbf p$ on the coordinate
indices $\{1,\ldots,d_j\}$ as follows. Let $Q$ be the matrix from
Lemma~\ref{lem:sampler} for $W_{j+1}$. Form four distributions by
normalizing each of the following sequences over $a$:
\[
 \|(U_j)_{a,:}\|^2,\qquad
 \|(W_j)_{a,:}\|^2,\qquad
 \|Q_{a,:}\|^2,\qquad
 \|(W_{j+1})_{:,a}\|^2.
\]
(use the uniform distribution for any sequence that is identically
zero), and let $\mathbf p$ be the average of the four distributions.
Since $\mathbf p$ gives weight $1/4$ to each normalized sequence,
\[
 \|Q_{a,:}\|^2\le 4p_a\|Q\|_F^2=4rp_a,\qquad
 \|(W_{j+1})_{:,a}\|^2
 \le 4p_a\|W_{j+1}\|_F^2\le 4b_{j+1}^2p_a.
\]
Thus \eqref{eq:sampler-weights} holds with $b=b_{j+1}$.
Applying the same argument to the first two sequences gives
\begin{equation}\label{eq:row-mass}
 \|(U_j)_{a,:}\|\le 2\sqrt{p_a}\|U_j\|_F,\qquad
 \|(W_j)_{a,:}\|\le 2\sqrt{p_a}b_j.
\end{equation}

\item[(b)] For each index $a$ with $p_a>0$, set
$s_a=(m_jp_a)^{-1/2}$. Choose a nearest point
$\boldsymbol{\rho}_a\in\mathcal R_j$ to the rescaled row
$s_a(U_j)_{a,:}$. Choose $g_a\in\mathcal G_j$ by applying
Lemma~\ref{lem:scalar-activation} to
$u\mapsto s_a\phi_j(u/s_a)$.

\item[(c)] Draw $a_1,\ldots,a_{m_j}$ independently from $\mathbf p$.
For each $\tau=1,\ldots,m_j$, set row $\tau$ of $R_j$ to
$\boldsymbol{\rho}_{a_\tau}$ and set $g^{(j)}_\tau=g_{a_\tau}$.

\item[(d)] Let $U_{j+1}$ be the matrix $U$ supplied by
Lemma~\ref{lem:sampler} for $W_{j+1}$, $\mathbf p$, and the draws
in step~(c).
\end{enumerate}
Finally, choose the output vector $\widetilde{\bw}\in\mathcal R_k$ to be the nearest vector to $U_k$.
\end{construction}

The construction produces a description in $\mathcal D$.
Indeed, $\|U_1\|_F\le b_1=\varrho_1$, and Lemma~\ref{lem:sampler}
gives $\|U_j\|_F\le\varrho_j$ for $2\le j\le k$. By
\eqref{eq:row-mass}, the rescaled rows in step~(b) have norm at most
$2\varrho_j/\sqrt{m_j}$, so the row nets apply. The description stores
the rounded rows, the activation choices, and the rounded output layer vector.
The sampled indices, the distributions, and the matrices $U_j$
are discarded.

\paragraph{Each compressed layer is an instance of Lemma~\ref{lem:sampler}.}
Lemma~\ref{lem:sampler} applies to a vector $\bv\in\R^{d_j}$ that is fixed before the draws of layer $j$. The construction, however, does not compute such a $\bv$ explicitly, and instead computes the compressed layer only at certain drawn indices. Therefore, we need to show there exists a suitable full-width vector $\bv$ that it samples. To that end, fix the network input $\bx$ and the draws of layers $1,\ldots,j-1$. Define vectors $\bar\bz_j(\bx),\bar\bh_j(\bx)\in\R^{d_j}$ as follows: for each $a$ with $p_a>0$, let
\begin{equation}\label{eq:ghost}
 \bar z_{j,a}(\bx)=\frac1{s_a}\operatorname{clip}_{\theta_j}\big(\boldsymbol\rho_a\cdot\bc_{j-1}(\bx)\big),\qquad
 \bar h_{j,a}(\bx)=\frac1{s_a}\,g_a\big(s_a\,\bar z_{j,a}(\bx)\big),
\end{equation}
and let $\bar z_{j,a}(\bx)=\bar h_{j,a}(\bx)=0$ if $p_a=0$. Equivalently, since $\theta_j/s_a=2b_j\sqrt{p_a}$, we have $\bar z_{j,a}(\bx)=\operatorname{clip}_{2b_j\sqrt{p_a}}\big((\boldsymbol\rho_a/s_a)\cdot\bc_{j-1}(\bx)\big)$. These vectors depend only on the earlier draws, so they are fixed before the draws of layer $j$. They are used only in the analysis. Informally, $\bar\bz_j(\bx)$ and $\bar\bh_j(\bx)$ are \emph{final} estimates of the preactivation $\bz_j(\bx)$ and the activation $\bh_j(\bx)$. In contrast, $\widehat\bz_j(\bx)=U_j\bc_{j-1}(\bx)$, defined below, is the \emph{initial} estimate of $\bz_j(\bx)$, before rounding the rows and clipping.

\begin{lemma}\label{lem:instance}
Fix $\bx$ and the draws of layers $1,\ldots,j-1$. Then $\bc_j(\bx)=\bo(\bar\bh_j(\bx))$, with $\bo$ as in Lemma~\ref{lem:sampler} for $W=W_{j+1}$. Hence $\widehat\bz_{j+1}(\bx):=U_{j+1}\bc_j(\bx)=U_{j+1}\bo(\bar\bh_j(\bx))$, so Lemma~\ref{lem:sampler} applies to $\widehat\bz_{j+1}(\bx)$ with $\bv=\bar\bh_j(\bx)$.
\end{lemma}
\begin{proof}
By step~(c), coordinate $\tau$ of the compressed layer is $g_{a_\tau}\big(\operatorname{clip}_{\theta_j}(\boldsymbol\rho_{a_\tau}\cdot\bc_{j-1}(\bx))\big)=s_{a_\tau}\bar h_{j,a_\tau}(\bx)$. Since $s_a=(m_jp_a)^{-1/2}$, this equals $\bo(\bar\bh_j(\bx))_\tau$.
\end{proof}

\subsection{Step 4: Error of the random compression}\label{sec:dissipation}

In this step we show that the random compression of Step~3 is accurate: for every network $f$, the expected squared distance between $f$ and its compressed version is at most $t^2$. Lemma~\ref{lem:one-layer} bounds how the error changes through a single layer, Proposition~\ref{prop:encoder-error} combines these bounds over all layers, and Proposition~\ref{prop:empirical-cover} then combines this with Lemma~\ref{lem:count} to bound the size of a radius-$t$ cover. In what follows, we let $\|u\|_*^2=\E\|u\|_X^2$, the expectation being over all draws, and denote $\widehat \bz_1=U_1\bc_0$.

\begin{lemma}[One layer]\label{lem:one-layer}
Condition on the draws before step $j$ and fix $\bx$. With $\bz=\bz_j(\bx)$, $\bh=\bh_j(\bx)$, $\widehat \bz=\widehat \bz_j(\bx)$, $\bar\bz=\bar\bz_j(\bx)$ and $\bar\bh=\bar\bh_j(\bx)$:
\begin{gather}
 \|\bar\bz-\bz\|\le\|\widehat \bz-\bz\|+\alpha\|\bc_{j-1}(\bx)\|,\qquad \|\bar\bz\|\le\|\widehat \bz\|+\alpha\|\bc_{j-1}(\bx)\|,\label{eq:row-rounding}\\
 \|\bar\bh-\bh\|^2\le\|\bar\bz-\bz\|^2+c_3\delta\big[\|\bz\|^2-\|\bh\|^2+\|\bar\bz\|^2-\|\bar\bh\|^2\big]+c_3\alpha(\|\bz\|+\|\bar\bz\|),\qquad \|\bar\bh\|\le\|\bar\bz\|,\label{eq:activation-rounding}
\end{gather}
where $c_3$ is the universal constant from Lemma~\ref{lem:scalar-activation}.  Moreover, if $\lambda\ge(1+\lambda)\delta$, then over the draws of step $j$,
\begin{equation}\label{eq:conditional-energy}
 \E\big[\|\widehat \bz_{j+1}-\bz_{j+1}\|^2+\lambda\|\widehat \bz_{j+1}\|^2\big]\le\|\bar\bh-\bh\|^2+\lambda\|\bar\bh\|^2+\frac{(1+\lambda)\delta\|\bar\bh\|^2}{k},\qquad \E\|\bc_j(\bx)\|^2=\|\bar\bh\|^2 .
\end{equation}
\end{lemma}
\begin{proof}
The rounded rows $\boldsymbol{\rho}_a/s_a$ differ from $(U_j)_{a,:}$ by at most $\alpha\sqrt{p_a}$, so the rounded matrix differs from $U_j$ by at most $\alpha$ in Frobenius norm. Since $\|\bx\|\le1$, the weight matrices are contractions and $|\phi_i(s)|\le|s|$ for all $i$, we have $\|\bh_{j-1}(\bx)\|\le1$. Hence, by Cauchy--Schwarz and \eqref{eq:row-mass}, $|z_a|=|(W_j)_{a,:}\bh_{j-1}(\bx)|\le2b_j\sqrt{p_a}$, so clipping to an interval containing $0$ and $z_a$ can only decrease $|u|$ and $|u-z_a|$; this gives \eqref{eq:row-rounding}. 

To prove \eqref{eq:activation-rounding}, fix a coordinate $a$ with $p_a>0$, and apply \eqref{eq:loss-profile} to the rescaled activation $u\mapsto s_a\phi_j(u/s_a)$ and its approximation $g_a$, at the points $s_az_a$ and $s_a\bar z_a$. Both points lie in $[-\theta_j,\theta_j]$, by the bound $|z_a|\le2b_j\sqrt{p_a}$ above and by clipping. Since $g_a(s_a\bar z_a)=s_a\bar h_a$ and $s_a\phi_j(z_a)=s_ah_a$, dividing by $s_a^2$ gives
\[
 (\bar h_a-h_a)^2\le(\bar z_a-z_a)^2+c_3\delta\big[z_a^2-h_a^2+\bar z_a^2-\bar h_a^2\big]+\frac{c_3\beta}{s_a}\big(|z_a|+|\bar z_a|\big).
\]
(For $a$ with $p_a=0$, all four quantities vanish: $\bar z_a=\bar h_a=0$ by definition, and row $a$ of $W_j$ is zero, so $z_a=h_a=0$.) Summing over $a$, and using Cauchy--Schwarz with $\sum_a s_a^{-2}=m_j$ and $\beta=\alpha/\sqrt{m_j}$ to get $\sum_a\frac{\beta}{s_a}(|z_a|+|\bar z_a|)\le\alpha(\|\bz\|+\|\bar\bz\|)$, proves the first inequality in \eqref{eq:activation-rounding}. The second, $\|\bar\bh\|\le\|\bar\bz\|$, follows from $|g_a(y)|\le|y|$ in \eqref{eq:relative-activation}.

To prove \eqref{eq:conditional-energy}, write $W=W_{j+1}$, so that $\bz_{j+1}=W\bh$. By Lemmas~\ref{lem:instance} and~\ref{lem:sampler}, $\widehat \bz_{j+1}$ has mean $W\bar\bh$, so
\[
 \E\big[\|\widehat\bz_{j+1}-W\bh\|^2+\lambda\|\widehat\bz_{j+1}\|^2\big]=\|W(\bar\bh-\bh)\|^2+\lambda\|W\bar\bh\|^2+(1+\lambda)\E\|\widehat\bz_{j+1}-W\bar\bh\|^2 .
\]
Use $\|W(\bar\bh-\bh)\|\le\|\bar\bh-\bh\|$, $\lambda\|W\bar\bh\|^2=\lambda\|\bar\bh\|^2-\lambda(\|\bar\bh\|^2-\|W\bar\bh\|^2)$ and \eqref{eq:relative-sampler}. The coefficient of $\|\bar\bh\|^2-\|W\bar\bh\|^2$ is then $(1+\lambda)\delta-\lambda\le0$. For the last claim, $\bc_j(\bx)=\bo(\bar\bh)$ by Lemma~\ref{lem:instance}, and $\bar h_a=0$ whenever $p_a=0$, so the last statement of Lemma~\ref{lem:sampler} applies.
\end{proof}

\begin{proposition}[Accuracy]\label{prop:encoder-error}
For $c_*$ large, every $f$ satisfies $\E\|c_{\mathbf d(f)}-f\|_X^2\le t^2$. Hence some $\mathbf d\in\mathcal D$ has $\|c_{\mathbf d}-f\|_X\le t$, and $\mathcal C(t)$ is a radius-$t$ cover.
\end{proposition}
\begin{proof}
Let $\lambda=(2c_3+4)\delta<1$, so that $\lambda\ge(1+\lambda)\delta$ and $\lambda\ge c_3\delta$. Track the potential $\psi_j=\|\widehat \bz_j-\bz_j\|_*^2+\lambda\|\widehat \bz_j\|_*^2$.

\emph{Start.} $\|\bc_0(\bx)\|,\|\widehat \bz_1(\bx)\|\le1$, and since the $(m_0+1)$-th largest eigenvalue of $\Sigma$ is at most $\operatorname{tr}\Sigma/(m_0+1)\le1/(m_0+1)$,
\[
 \|\widehat \bz_1-\bz_1\|_X^2=\operatorname{tr}\big(W_1(I-\Pi\Pi^\top)\Sigma(I-\Pi\Pi^\top)W_1^\top\big)\le \frac{b_1^2}{m_0+1}\le\delta .
\]
So $\psi_1\le\delta+\lambda$.

\emph{Step.} Suppose $\psi_j\le1$ and $\|\bc_{j-1}\|_*\le3$, so $\|\widehat \bz_j\|_*\le2$. Averaging \eqref{eq:conditional-energy} and then using \eqref{eq:activation-rounding} (with $\lambda\ge c_3\delta$ and $\|\bar\bh_j\|\le\|\bar\bz_j\|$) and \eqref{eq:row-rounding},
\[
 \psi_{j+1}\le\|\bar\bz_j-\bz_j\|_*^2+\lambda\|\bar\bz_j\|_*^2+c_3\delta\big(\|\bz_j\|_X^2-\|\bh_j\|_X^2\big)+c\alpha+\frac{18\delta}{k}\le \psi_j+c_3\delta\big(\|\bz_j\|_X^2-\|\bh_j\|_X^2\big)+\frac{c\delta}{k},
\]
where we used $\|\bar\bz_j\|_*\le2+3\alpha\le3$. Also $\|\bc_j\|_*=\|\bar\bh_j\|_*\le\|\bar\bz_j\|_*\le3$.

\emph{Sum.} Since $\|\bh_j\|_X\le\|\bz_j\|_X\le\|\bh_{j-1}\|_X$, we have $\sum_j(\|\bz_j\|_X^2-\|\bh_j\|_X^2)\le\sum_j(\|\bh_{j-1}\|_X^2-\|\bh_j\|_X^2)\le1$. Hence $\psi_j\le c\delta\le1$ for all $j$, which also closes the induction. At the output, $\|U_k\bc_{k-1}-f\|_*\le\sqrt{c\delta}$, and rounding $U_k$ to $\widetilde \bw$ costs at most $3\alpha$. So $(\E\|c_{\mathbf d(f)}-f\|_X^2)^{1/2}\le\sqrt{c\delta}+3\alpha\le t$ for $c_*$ large.
\end{proof}

Together with Lemma~\ref{lem:count}, we get the following:

\begin{proposition}[Empirical cover]\label{prop:empirical-cover}
For every sample in the unit ball and $0<t\le1$,
\begin{equation}\label{eq:sharp-entropy}
 \log\mathcal N(t)\le \frac{c}{t^4}\log^3\!\Big(\frac{2k\max_{j<k}b_j}{t}\Big)\sum_{j=1}^{k-1}b_j^2b_{j+1}^2 .
\end{equation}
\end{proposition}

\subsection{Step 5: From the cover to Rademacher complexity via the Dudley integral}\label{sec:chaining}\label{sec:single-cover}

Fix a sample $X=(\bx_1,\ldots,\bx_n)$ in the unit ball, and let $\widehat\Rad_X(\Fcal)=\E_{\bxi}\sup_{f\in\Fcal}\frac1n\sum_{i=1}^n\xi_if(\bx_i)$. After the reduction of Step~1, $|f(\bx)|\le1$ on the unit ball, so $\|f\|_X\le1$ for all $f\in\Fcal$. 

By the Dudley entropy integral (see \cite[Lemma A.3]{sst}\footnote{\cite[Lemma A.3]{sst} uses covers by elements of $\Fcal$, whereas the elements of $\mathcal C(t)$ need not be induced by networks in $\Fcal$. However, by the triangle inequality, an arbitrary radius-$t/2$ cover induces a radius-$t$ cover of at most the same size, involving only elements in $\Fcal$ (simply by associating each element in our cover with a nearby element in $\Fcal$). This is why $\mathcal N(t/2)$ appears in the displayed equation.}), for every $0<\epsilon\le1$,
\[
 \widehat\Rad_X(\Fcal)\le\frac\epsilon2+\frac{C}{\sqrt n}\int_{\epsilon/8}^1\sqrt{\log\mathcal N(t/2)}\,dt .
\]
 for some universal constant $C>0$. 

\begin{proof}[Proof of Theorem~\ref{thm:main}]
Let $A=\sum_{j=1}^{k-1}b_j^2b_{j+1}^2$ and fix $0<\epsilon\le1$. 

For $t\ge\epsilon/8$, Proposition~\ref{prop:empirical-cover} at radius $t/2$ gives
\[
 \sqrt{\log\mathcal N(t/2)}\le c\sqrt A\,t^{-2}\log^{3/2}\!\Big(\frac{32k\max_{j<k}b_j}{\epsilon}\Big)\le c'\sqrt A\,t^{-2}\log^{3/2}\!\Big(\frac{2k\max_{j<k}b_j}{\epsilon}\Big),
\]
using $\log(16y)\le5\log y$ for $y\ge2$. Since $\int_{\epsilon/8}^1t^{-2}\,dt\le8/\epsilon$,
\[
 \widehat\Rad_X(\Fcal)\le\frac\epsilon2+\frac{c''\sqrt A}{\epsilon\sqrt n}\log^{3/2}\!\Big(\frac{2k\max_{j<k}b_j}{\epsilon}\Big)\ \le\ \epsilon
 \qquad\text{whenever}\qquad n\ge\frac{4c''^2A}{\epsilon^4}\log^3\!\Big(\frac{2k\max_{j<k}b_j}{\epsilon}\Big) .
\]
This holds for every sample in the unit ball, so it bounds $\Rad_n(\Fcal)$.

The last term of $A$ is $b_{k-1}^2b_k^2=b_{k-1}^2\le b_{k-2}^2b_{k-1}^2$, since we consider rescaled networks where $b_k=1$ and $k\ge3$. So $A\le2\sum_{j=1}^{k-2}b_j^2b_{j+1}^2$. Undoing the reduction of Step~1 proves the theorem.
\end{proof}

\bibliographystyle{plain}
\bibliography{bib}

\appendix
\section{Technical results for the upper bound}\label{app:upper-details}
\subsection{\texorpdfstring{Proof of Lemma~\ref{lem:sampler}}{Proof of the sampling lemma}}\label{app:sampler-proof}

Let $m'=\lceil c_2b^2\log(2kb)\rceil$ and $m''=\lceil16b^2/\delta\rceil$, so $m=m'+m''$. The first $m'$ draws estimate $Q^\top\bv$ by sketched least squares, and the last $m''$ draws estimate the rest.

Each of the $r$ singular values above $1/2$ contributes more than $1/4$ to $\|W\|_F^2\le b^2$, so $r\le4b^2$. Write $\bv=QQ^\top\bv+\bv_\perp$ with $\bv_\perp\perp\operatorname{col}(Q)$. The matrix $I-W^\top W$ is positive semidefinite, maps $\operatorname{col}(Q)$ and its orthogonal complement to themselves, and has eigenvalues at least $3/4$ on the complement. Hence
\begin{equation}\label{eq:perp-loss}
 \|\bv\|^2-\|W\bv\|^2\ge\tfrac34\|\bv_\perp\|^2 .
\end{equation}

\paragraph{Estimating $Q^\top\bv$.} Let $S$ be the $m'\times d$ sampling matrix with rows $\be_{a_\tau}^\top/\sqrt{m'p_{a_\tau}}$, for the first $m'$ draws. Then $(SQ)^\top SQ$ is a sum of $m'$ independent positive semidefinite matrices $Q_{a,:}^\top Q_{a,:}/(m'p_a)$. By \eqref{eq:sampler-weights} each has norm at most $4r/m'$, and their means sum to $Q^\top Q=I$. Let $\mathcal E$ be the event that all eigenvalues of $(SQ)^\top SQ$ lie in $[1/2,3/2]$. By the matrix Chernoff bound \cite[Theorem~1.1]{tropp},
\[
 \Pr(\mathcal E^c)\le2r\exp\Big(-\frac{cm'}{r}\Big)\le\frac1k
\]
for $c_2$ large. Assuming $\mathcal E$ holds, let $\widehat\bq$ be the sketched least-squares solution \cite{dmms},
\[
 \widehat\bq=\big((SQ)^\top SQ\big)^{-1}(SQ)^\top S\bv ,
\]
and let $\widehat\bq=0$ off $\mathcal E$ and if $r=0$. Since $\mathcal E$ depends only on the draws, $\widehat\bq$ is linear in $\bv$ for fixed draws. Since $S\bv=SQQ^\top\bv+S\bv_\perp$, on $\mathcal E$ we have
\[
 \widehat\bq-Q^\top\bv=\big((SQ)^\top SQ\big)^{-1}(SQ)^\top S\bv_\perp,
 \qquad\text{so}\qquad
 \|\widehat\bq-Q^\top\bv\|\le2\|(SQ)^\top S\bv_\perp\| .
\]
The vector $(SQ)^\top S\bv_\perp$ is a sum of $m'$ independent terms $Q_{a,:}^\top(\bv_\perp)_a/(m'p_a)$ with total mean $Q^\top\bv_\perp=0$. So, as in approximate matrix multiplication \cite{dkm}, by \eqref{eq:sampler-weights} and $m'\ge16r$,
\[
 \E\|(SQ)^\top S\bv_\perp\|^2\le\frac1{m'}\sum_a\frac{\|Q_{a,:}\|^2(\bv_\perp)_a^2}{p_a}\le\frac{4r}{m'}\|\bv_\perp\|^2\le\frac{\|\bv_\perp\|^2}4 .
\]
If $\mathcal E$ does not hold, $\|\widehat\bq-Q^\top\bv\|=\|Q^\top\bv\|\le\|\bv\|$. Combining the two cases,
\begin{equation}\label{eq:chat-error}
 \E\|\widehat\bq-Q^\top\bv\|^2\le\|\bv_\perp\|^2+\frac{\|\bv\|^2}{k} .
\end{equation}

\paragraph{Estimating the rest.} Using the last $m''$ draws, let
\[
 \widehat\bu=WQ\widehat\bq+\frac1{m''}\sum_{\text{last draws }a}\frac{W_{:,a}\,(v_a-Q_{a,:}\widehat\bq)}{p_a} .
\]
Conditional on $\widehat\bq$, the sum is the unbiased estimator of $W(\bv-Q\widehat\bq)$ from \cite{dkm}. By \eqref{eq:sampler-weights} and $m''\ge16b^2/\delta$, its variance is at most $(4b^2/m'')\|\bv-Q\widehat\bq\|^2\le(\delta/4)\|\bv-Q\widehat\bq\|^2$. Hence $\E\widehat\bu=W\bv$. Moreover, $\|\bv-Q\widehat\bq\|^2=\|\bv_\perp\|^2+\|Q^\top\bv-\widehat\bq\|^2$, so by \eqref{eq:chat-error} and \eqref{eq:perp-loss},
\[
 \E\|\widehat\bu-W\bv\|^2\le\frac\delta4\Big(2\|\bv_\perp\|^2+\frac{\|\bv\|^2}{k}\Big)\le\delta\Big(\|\bv\|^2-\|W\bv\|^2+\frac{\|\bv\|^2}{k}\Big).
\]

\paragraph{The matrix $U$.} For fixed draws, every step above is linear in the observations $\bo(\bv)$, so $\widehat\bu=U\bo(\bv)$ for a matrix $U$ determined by $W$, $\mathbf p$ and the draws. To bound $\|U\|_F$, note that $S\bv=\sqrt{m/m'}\,(\bo(\bv)_1,\ldots,\bo(\bv)_{m'})$. So on $\mathcal E$ we have $\widehat\bq=M\bo(\bv)$, where $\|M\|_{\op}\le2\sqrt{3/2}\sqrt{m/m'}$ and $M$ has rank at most $r$. Since $r\le4b^2$ and $m'\ge64b^2$,
\[
 \|M\|_F\le\sqrt r\,\|M\|_{\op}\le3\sqrt{\frac{rm}{m'}}\le\sqrt m .
\]
In $\widehat\bu$, the vector $\widehat\bq$ is multiplied by a matrix of operator norm at most $1+4b\sqrt r\le1+8b^2$, and the last $m''$ observations enter with total Frobenius norm at most $2b\sqrt m$. Hence $\|U\|_F\le c_1m(1+b)^2$.

Finally, $\E\|\bo(\bv)\|^2=\sum_{a:\,p_a>0}v_a^2$, which equals $\|\bv\|^2$ if $v_a=0$ whenever $p_a=0$.

\subsection{Cover for the Activations}
\begin{lemma}[Activation cover]\label{lem:scalar-activation}
Let $\theta,\beta>0$ and $0<\delta\le1/4$. There is a set $\mathcal G$ of functions on $[-\theta,\theta]$ with $\log|\mathcal G|\le c\delta^{-1}\log^2(2+\theta/\beta)$ such that for every 1-Lipschitz $\phi$ with $\phi(0)=0$ some $g\in\mathcal G$ satisfies, for $|y|\le\theta$,
\begin{equation}\label{eq:relative-activation}
 |g(y)|\le|y|,\qquad |g(y)-\phi(y)|\le2\delta\operatorname{sh}(y)+4\beta,\qquad \operatorname{sh}(y)=|y|-|\phi(y)|,
\end{equation}
and consequently, for a universal constant $c_3>0$ and all $|x|,|y|\le\theta$,
\begin{equation}\label{eq:loss-profile}
 (g(y)-\phi(x))^2\le(y-x)^2+c_3\delta\big[x^2-\phi(x)^2+y^2-g(y)^2\big]+c_3\beta(|x|+|y|).
\end{equation}
\end{lemma}

\begin{proof}
Without loss of generality, consider the ray $y=u\ge0$ (the other ray is symmetric). The functions $a_\pm(u)=u\pm\phi(u)$ are nondecreasing, 2-Lipschitz, take values in $[0,2\theta]$, and satisfy
\[
 \min\big(a_+(u),a_-(u)\big)=u-|\phi(u)|=\operatorname{sh}(u)\qquad\text{for every }u\ge0 .
\]
Take a grid of points with spacing at most $\beta$ on $[0,\theta]$, and the thresholds $\beta(1+\delta)^l$ for $l=0,1,\ldots$, up to $2\theta$. There are $O(\delta^{-1}\log(2+\theta/\beta))$ thresholds. For a nondecreasing function $a$, record, for each threshold, the first grid point at which $a$ reaches it. At $u$, let $\tilde a(u)$ be the largest threshold that $a$ has reached at the grid point just below $u$ (or $0$ if there is none). Then
\[
 0\le a(u)-\tilde a(u)\le\delta a(u)+3\beta .
\]
Recording $a_+$ and $a_-$ on both rays gives $\log|\mathcal G|\le c\delta^{-1}\log^2(2+\theta/\beta)$.

\emph{Decoding, and proof of \eqref{eq:relative-activation}.} If $\tilde a_-(u)\le\tilde a_+(u)$, put $\widehat\phi(u)=u-\tilde a_-(u)$; otherwise put $\widehat\phi(u)=\tilde a_+(u)-u$. Let $g(u)$ be $\widehat\phi(u)$ clipped to $[-u,u]$, so $|g(u)|\le u$. Let $a_\sigma$ be the function used. Its estimate is $\min(\tilde a_+(u),\tilde a_-(u))\le\operatorname{sh}(u)$, so $a_\sigma(u)\le(\operatorname{sh}(u)+3\beta)/(1-\delta)$. Hence, using $\delta\le1/4$,
\[
 |\widehat\phi(u)-\phi(u)|=a_\sigma(u)-\tilde a_\sigma(u)\le\delta a_\sigma(u)+3\beta\le2\delta\operatorname{sh}(u)+4\beta .
\]
Clipping keeps this bound, because $\phi(u)\in[-u,u]$.

\emph{Proof of \eqref{eq:loss-profile}.} If $x$ and $y$ have opposite signs, then $|g(y)-\phi(x)|\le|y|+|x|=|y-x|$, and we are done. Otherwise,
\[
 (g(y)-\phi(x))^2-(\phi(y)-\phi(x))^2=(g(y)-\phi(y))(g(y)+\phi(y)-2\phi(x))\le2|g(y)-\phi(y)|(|x|+|y|).
\]
By \eqref{eq:relative-activation}, it suffices to bound $\operatorname{sh}(y)(|x|+|y|)$. On each ray, $\operatorname{sh}$ is nondecreasing in $|y|$. If $|y|\le|x|$, then
\[
 \operatorname{sh}(y)(|x|+|y|)\le2|x|\operatorname{sh}(x)\le2\big(x^2-\phi(x)^2\big).
\]
If $|y|>|x|$, then \eqref{eq:relative-activation} gives $\operatorname{sh}(y)\le2(|y|-|g(y)|)+8\beta$, so
\[
 \operatorname{sh}(y)(|x|+|y|)\le4\big(y^2-g(y)^2\big)+16\beta|y| .
\]
Both bracketed terms in \eqref{eq:loss-profile} are nonnegative, since $|\phi(x)|\le|x|$ and $|g(y)|\le|y|$. So in the same-sign case, using $(\phi(y)-\phi(x))^2\le(y-x)^2$, \eqref{eq:relative-activation}, the two bounds above and $\delta\le1/4$,
\begin{align*}
 (g(y)-\phi(x))^2
 &\le(y-x)^2+4\delta\operatorname{sh}(y)(|x|+|y|)+8\beta(|x|+|y|)\\
 &\le(y-x)^2+16\delta\big[x^2-\phi(x)^2+y^2-g(y)^2\big]+64\delta\beta|y|+8\beta(|x|+|y|)\\
 &\le(y-x)^2+16\delta\big[x^2-\phi(x)^2+y^2-g(y)^2\big]+24\beta(|x|+|y|).
\end{align*}
The opposite-sign case satisfies the same bound, so \eqref{eq:loss-profile} holds with $c_3=24$.
\end{proof}

\end{document}